%% file: main.tex
\documentclass{article}

\usepackage[dblblindworkshop,final]{neurips_2026}
\workshoptitle{Principles of Generative Modeling (PriGM)}

\usepackage[T1]{fontenc}
\usepackage[utf8]{inputenc}
\usepackage{microtype}
\usepackage{graphicx}
\usepackage{amsmath,amssymb,amsfonts}
\usepackage{booktabs}
\usepackage{xcolor}
\usepackage{url}
\usepackage[colorlinks=true,allcolors=blue]{hyperref}
\usepackage{wrapfig}
\usepackage{amsthm}
\newtheorem{conjecture}{Conjecture}
\newtheorem{remark}{Remark}

\renewcommand{\arraystretch}{0.95}

\title{Separating Rate from Signal in Per-Token Masking Schedules in Diffusion Language Models}

\author{%
  Övgü Özdemir \qquad Erdem Akagündüz \\
  Graduate School of Informatics \\
  Middle East Technical University, Ankara, Türkiye \\
  \texttt{\{ovgu.ozdemir, akaerdem\}@metu.edu.tr}
}

\begin{document}
\maketitle

\begin{abstract}
Masked diffusion language models corrupt text by replacing tokens with a mask symbol, and in the standard formulation every token is masked with the same probability. Several methods make that probability depend on a per-token weight derived from a signal such as corpus frequency. Such a schedule can change three things at once: the masking rate, the spread of the weights across tokens, and which token receives which weight. Only the last carries token-level information, and reported gains have not been separated among the three. We give a protocol of three matched controls that separates them. Two practices accompany it: fixing the mean weight by construction, and a check, run before training, that the weights order tokens as intended. Using an $80$M-parameter model on WikiText-103, we apply the protocol to BERT similarity, which measures how typical a token is of its context. The BERT-weighted schedule improves test perplexity over the uniform baseline by $2.8\%$, but its weights average above one, so it also masks fewer tokens. A constant weight carrying no token-level information reproduces $79.1\%$ of the gain, and removing the mean shift while keeping the ordering leaves perplexity within seed noise of the baseline. For BERT similarity, the masking rate rather than the token-level assignment thus accounts for most of the in-domain gain, though a small assignment effect is not excluded; out of domain, $59.3\%$ of its gain on LAMBADA survives removing the mean shift. We then test two further signals at a matched masking rate. KeyBERT relevance, which measures how topical a token is, does no better than BERT similarity. The conclusion does not extend to corpus frequency: at a fixed rate and spread, frequency weights are worse than the same weights permuted, so there the assignment matters.
\end{abstract}

\section{Introduction}

\looseness=-1 Masked diffusion language models \citep{austin2021structured,lou2024discrete,sahoo2024simple} learn to reverse a corruption process that replaces tokens with an absorbing \texttt{[MASK]} symbol. Unlike autoregressive models \citep{brown2020gpt3,touvron2023llama,achiam2023gpt4}, they use bidirectional context and can generate several tokens in parallel, and they have recently been scaled to comparable sizes \citep{nie2025llada}. In the standard formulation every token is masked with the same probability at a given timestep, and this remains the default at scale. Several methods depart from this uniform default. DiffusionBERT \citep{he2023diffusionbert} uses a \emph{spindle} schedule that raises each token's masking probability by its frequency-based information, so rare tokens are corrupted earlier and generated last. \citet{kosmopoulou2025frequency} likewise mask rare tokens more and rescale to the target rate, so their masking rate cannot drift, a confound we quantify for our own weights. GenMD4 \mbox{\citep{shi2024md4}} instead learns one exponent per vocabulary entry $x$, $1-\alpha_{t,x}=t^{w_x}$. Our schedules use the same exponent form, $p_{i,t}=(1-\alpha_t)^{w_i}$, which preserves the independent-Markov structure. Unlike GenMD4's, their weights are computed in advance from external signals, and two of our three signals depend on context rather than only on the token type.

\looseness=-1 A per-token schedule can change three things at once: the \emph{masking rate}, the fraction of tokens masked averaged over $t$; the spread of the weights across tokens; and which token receives which weight. Only the third carries token-level information, and if the first is responsible for a gain, the same gain is available from a change of noise schedule that needs no per-token signal. To our knowledge, reported gains have not been separated among the three. We supply a protocol for doing so: three matched controls that respectively keep only the mean weight, destroy only the assignment, and remove only the mean shift. Two practices accompany it: fixing the mean weight by construction, so that it cannot drift, and a check, run before training, that the weights order tokens as the design intends. Section~\ref{sec:diag} applies the check, and Appendix~\ref{app:rec} lists ways to fix the mean.

Published schedules do not fit the controls directly: DiffusionBERT's forward process is non-Markovian, and \citet{kosmopoulou2025frequency} fix the masking rate by construction, which leaves no mean shift to test. We therefore construct our own test schedule; no published method uses its weights, so findings about it demonstrate the protocol and make no claim about the literature. Our frequency schedule places a frequency signal of the kind used by both methods inside our parameterization; it reproduces neither, so its result is not a verdict on either. The protocol transfers to any schedule that raises the uniform masking probability to a per-token power, and the mean-shift arithmetic of Section~\ref{sec:diag} to any whose weights do not average to one.

Our test schedule is \emph{BERT-similarity weighting} (BERT-weighted below), whose weights reflect how typical a token is of its context. A token's weight $w_i$ is an affine function of the clipped cosine similarity between its contextual BERT embedding \citep{devlin2019bert} and the mean embedding of the paragraph containing it, and token $i$ is masked with probability $p_{i,t}=(1-\alpha_t)^{w_i}$, where $1-\alpha_t$ is the uniform masking probability, so a larger weight means less masking. A model trained with it on WikiText-103 improves on the uniform baseline by $2.8\%$ in test perplexity and by $9.1\%$ out of domain on LAMBADA, which is what makes the attribution question worth asking. We then compare two further signals, each at a matched masking rate: KeyBERT relevance \citep{grootendorst2020keybert}, which ranks tokens by how topical they are, and corpus frequency, which has its own shuffled control.

\section{Background}
\label{sec:bg}

\paragraph{Masked diffusion.}
\looseness=-1 MDLM \citep{sahoo2024simple} masks each token independently with probability $1-\alpha_t$, where $\alpha_t$ decreases monotonically from $1$ at $t=0$ to approximately $0$ at $t=1$, giving $q(x_t\mid x_0)=\operatorname{Cat}(x_t;\,\alpha_t x_0+(1-\alpha_t)m)$ for a token $x_0$ and mask symbol $m$, both one-hot. A denoiser $x_\theta(x_t,t)$ is trained to predict the clean tokens by minimizing a continuous-time negative ELBO, a weighted cross-entropy over the masked positions. We use MDLM's log-linear schedule, $1-\alpha_t=(1-\epsilon)t$ with $\epsilon=10^{-3}$, under which that weight is $1/t$.

\paragraph{Per-token schedules.}
A per-token schedule gives each position $i$ a weight $w_i>0$ and masks it with probability
\begin{equation}
p_{i,t}=(1-\alpha_t)^{w_i}.
\label{eq:p}
\end{equation}
Because $1-\alpha_t<1$, a larger weight gives a smaller masking probability, so high-weight tokens are preserved longer; $w_i\equiv1$ recovers MDLM. Every schedule we study has this form and differs only in how $w$ is constructed. Unless stated otherwise, training also multiplies each position's loss by its $w_i$, which is the ELBO weight of its own masking process. Section~\ref{sec:diag} describes the weights, and Appendix~\ref{app:elbo} derives the loss weight.

\paragraph{Schedule invariance of the ELBO.}
\citet{sahoo2024simple} show that the continuous-time ELBO is invariant to the functional form of $\alpha_t$, as in continuous diffusion \citep{kingma2021vdm}: schedules give the same bound and differ only in the variance of its Monte Carlo estimator. Masked diffusion models are also time-agnostic: given the mask pattern, the optimal denoiser does not depend on $t$ \citep{zheng2024timeagnostic,ou2025radd}. A constant weight is a single schedule shared by every position, so the invariance covers it exactly.

\begin{remark}\label{rem:sched}
Under the log-linear schedule, a constant weight $w_i\equiv c$ is MDLM run on the time $s=(1-\epsilon)^{c-1}t^{c}$: its forward process at time $t$ is MDLM's at time $s$, and its weighted loss is MDLM's ELBO.
\end{remark}

\noindent Both mask every position with one probability, $((1-\epsilon)t)^{c}=(1-\epsilon)s$, and since $ds/s=c\,dt/t$, MDLM's weight $1/s$ becomes the weight $c/t$ that the loss applies. A constant weight therefore optimizes the same bound as the baseline, and any gain it gives comes from optimization under a finite budget; our first control, P1 (Section~\ref{sec:hyp}), is this case. For a per-token schedule each position runs on its own clock, and no single change of variables in $t$ covers them all. Whether the invariance still holds is open (Conjecture~\ref{conj:inv}, Appendix~\ref{app:elbo}). If it holds, the weights change only how a model is optimized, not the bound it can reach, though our loss is not exactly that bound when the weight depends on the hidden token (Appendix~\ref{app:elbo}). How a schedule is optimized does matter: clipping extreme mask rates, with no token-level information, lowers the estimator's variance and, for small block sizes, perplexity \mbox{\citep{arriola2025bd3lm}}. If the conjecture holds, the rate is therefore the more plausible explanation \emph{a priori}. Our results do not depend on the conjecture.

\section{Measuring the Weights}
\label{sec:diag}

\paragraph{Signals.}
\looseness=-1 We use three per-token signals, each mapped to a weight. \emph{BERT similarity} encodes each WikiText-103 line, a paragraph or heading of an article, with a frozen \texttt{bert-base-uncased} encoder, takes the last-layer state $h_j$ of each word piece $j$ and the mean $v$ of the line's states, and sets
\begin{equation}
w_j=\beta+\gamma\cdot\max(0,s_j),\qquad \beta=0.5,\ \gamma=1.5,
\label{eq:w}
\end{equation}
with $s_j$ the cosine similarity between $h_j$ and $v$; each model token takes the mean weight of the characters it spans, so $w_i\in[0.5,2.0]$. \emph{KeyBERT relevance} measures how close a word's embedding is to the embedding of its line under a sentence encoder, a standard keyword-extraction score of topical relevance; stop words receive the lowest weight. \emph{Corpus frequency} measures how common a token type is, through its unigram surprisal; rare tokens receive low weights and are masked first. The first two depend on context, the third only on the token type. Appendix~\ref{app:weights} gives the details, including how word-piece and word weights are carried to model tokens, and Figure~\ref{fig:example} an example.

\paragraph{The title-word check.}
\looseness=-1 The check needs no training. It asks whether a signal tracks importance, operationalized as topical relevance: we take $300$ WikiText-103 paragraphs from $150$ articles, each a single line scored as for training, and ask how often a title word of the article receives a higher weight than another content word of the same paragraph. BERT similarity fails the check: where chance is $50\%$, it ranks the title word higher in only $31.3\%$ of pairs, while KeyBERT relevance passes with $90.6\%$. Corpus frequency, at $45.8\%$, depends only on the token type and so cannot respond to what a paragraph is about; its figure says only that title words are slightly rarer than the content words around them.

\paragraph{What BERT similarity measures.}
The BERT-similarity weights track predictability. When BERT predicts masked tokens, tokens in the highest-weighted fifth have $2.24$ times lower surprisal than those in the lowest fifth, and surprisal falls steadily across the five groups. The weights are nonetheless nearly unrelated to token frequency: their correlation with log frequency is only $-0.017$. Similarity to the mean-pooled vector of a line thus measures typicality: how predictable a token is from its context. So that the conclusions do not rest on this one kind of signal, our experiments also test a topical one, KeyBERT relevance, at BERT-weighted's masking rate.

\paragraph{The mean shift.}
The BERT-similarity weights shift the mean weight away from one. Over all training tokens the mean weight is $1.178$, a shift of $+0.178$. A mean of one would need the clipped similarity to average $1/3$; it averages $0.452$. The shift was not chosen: it follows from two hand-chosen constants, the empirical similarity distribution and the alignment to model tokens. As a consequence, the schedule masks $0.462$ of tokens on average over $t$, against the uniform baseline's $0.500$; Table~\ref{tab:wstats} lists these rates for every arm.

\section{Hypothesis}
\label{sec:hyp}

Writing $w_i=\mu+\delta_i$ separates the weighting into the three properties named in the introduction: a mean $\mu$, the multiset of deviations $\{\delta_i\}$, which we call the spread, and the assignment of those deviations to positions.

\noindent\textbf{H.} For a per-token schedule of the form $p_{i,t}=(1-\alpha_t)^{w_i}$, the effect on model quality is governed by the masking rate that the mean weight $\mu=\mathbb{E}[w]$ induces, and not by the spread of the weights or by which token receives which weight.

H yields three predictions about the improvement of BERT-weighted over the uniform baseline, each tested by a matched control:
\begin{itemize}\itemsep0pt\parskip0pt
\item[\textbf{P1}] Replacing every weight with $\mu$, which removes all token-level information and keeps the mean, should recover much of the improvement.
\item[\textbf{P2}] Permuting the weights within each sequence, which preserves their multiset, and hence $\mu$ and the spread, and destroys only the assignment, should also recover much of it.
\item[\textbf{P3}] Subtracting a constant so that the mean weight is one, which keeps the spread and the ordering and removes only the mean shift, should remove most of it.
\end{itemize}

The controls match the mean weight, not the masking rate: $t^{w}$ is convex in $w$, so a schedule with spread masks slightly more than a constant one with the same mean. Averaged over $t$, P1 masks $0.459$ of tokens, slightly less than BERT-weighted's $0.462$, and P3 masks $0.504$, slightly more than the baseline's $0.500$; both gaps are under a tenth of the $0.038$ shift being tested and lean toward H.

\section{Experiments}
\label{sec:exp}

\paragraph{Setup.}
All models are trained from scratch on WikiText-103 \citep{merity2017pointer} with an $80.1$M-parameter DiT at sequence length $256$ for $50{,}000$ steps. This is $1.64$B token positions, a small budget at which all statements below hold. Each trained configuration, an \emph{arm}, differs from the others only in how $w$ is constructed and, unless stated otherwise, has three seeds. We report means $\pm$ standard deviations across seeds, and paired differences between arms, seed $k$ against seed $k$, as mean $\pm$ standard error. We evaluate on the WikiText-103 test and validation splits, the latter also selecting checkpoints, and out of domain on LAMBADA \citep{paperno2016lambada}. All perplexities use MDLM's unweighted, \emph{uniform-schedule} ELBO: for a per-token model this is a bound under a forward process it was not trained on, but it is the same bound for every arm, so the columns are comparable. Appendix~\ref{app:setup} gives the full configuration and evaluation details.

% Table 1 is generated by scripts/make_table_camera.py from results/results.csv.
% Do not edit the numbers here; regenerate instead.
\input{table1}

\paragraph{P1: the masking rate alone.}
The result supports P1. Setting every weight to the constant $\mu=1.178$ removes all token-level information: by Remark~\ref{rem:sched} the arm is MDLM with a different noise schedule and needs no scoring model. It reproduces $79.1\%$ of the improvement on the test split, $81.5\%$ on the validation split and $73.2\%$ on LAMBADA; on the test split it is $0.25$ ppl above BERT-weighted, $0.6$ standard errors.

\paragraph{P2: removing the assignment.}
The result is consistent with P2. Permuting the weights within each sequence preserves their multiset exactly and changes only which token receives which weight. It recovers $48.8\%$ of the improvement on the test split, $66.8\%$ on the validation split and $70.3\%$ on LAMBADA; the discussion returns to the test-split gap to BERT-weighted.

\paragraph{P3: removing the mean shift.}
The result supports P3 in domain and contradicts it out of domain. Subtracting $0.178$ sets the mean weight to one and leaves the spread and the ordering unchanged. In domain, test perplexity is $0.22$ above the baseline mean, inside its $0.81$ seed span; on LAMBADA $59.3\%$ of the improvement remains, $3.8$ standard errors from the baseline.

\paragraph{KeyBERT: a topical ranking at the same rate.}
A topical ranking does no better than BERT similarity. KeyBERT weights, shifted to BERT-weighted's masking rate, are $0.47\pm0.42$ ppl above BERT-weighted on the test split, inside seed noise. Their spread is not matched (Table~\ref{tab:main}), and we did not train a shuffled KeyBERT control, so we make no claim about the effect of its assignment.

\paragraph{Frequency: an assignment that raises perplexity.}
Frequency contradicts H. Frequency weights, set to the baseline's masking rate and the BERT-similarity weights' spread, are worse than the baseline on every seed, by $2.27\pm0.62$ ppl. The same weights permuted within each sequence are $0.06\pm0.42$ worse, so the assignment alone costs $2.21$ ppl, with a $95\%$ confidence interval of $0.75$ to $3.67$. Both further signals are in the lower block of Table~\ref{tab:main}.

\paragraph{Loss-estimator variance.}
A schedule could also help by lowering the variance of the Monte Carlo loss estimator \citep{arriola2025bd3lm}, but we find no support for this. Under the objective the perplexities use, all arms but frequency differ in variance by no more than seed noise, and frequency has the lowest variance and the worst perplexity. Training-time variance, gradient noise and clipping were not measured, so we cannot refute a variance explanation; Appendix~\ref{app:var} gives both variance measurements, and Figure~\ref{fig:varppl} shows the variance of every arm.

\section{Discussion and Limitations}
\label{sec:disc}

\paragraph{BERT similarity: the rate, not the signal.}
\looseness=-1 The evidence is consistent with the in-domain gain coming mainly from the masking rate: the controls that keep the rate keep much of the gain (P1, P2), the control that removes it removes the gain (P3), and a topical ranking at the same rate does no better. Neither the spread nor the assignment shows a clear effect, though a small assignment effect cannot be ruled out: P1 and P2, which differ only in the spread, are $0.36$ ppl apart on the test split, inside seed noise, and P2 and BERT-weighted, which differ only in the assignment, are $0.62$ ppl apart, $3.2$ standard errors. Since the constant-weight arm is MDLM with a different noise schedule (Remark~\ref{rem:sched}), most of the gain is available without any per-token signal. Why masking less helps at this budget is left to future work: the loss-estimator variance of the trained models does not explain it, and the next tests are gradient noise and the variance of a common objective tracked during training.

\paragraph{Frequency: an assignment tied to token identity.}
\looseness=-1 H does not hold for frequency: its weights worsen perplexity at a fixed rate and spread, and nearly all of the cost lies in the assignment, since the same weights permuted are at the baseline. Frequency weights are a fixed function of the token type, whereas the BERT-similarity weights vary within types and are nearly uncorrelated with frequency, so permuting them changes little about which tokens are masked when. Split by token frequency, the frequency arm loses on rare types and gains slightly on the most frequent ones, which is consistent with the time-aware tilt of Appendix~\ref{app:elbo} acting on token identity. H may therefore hold only for signals unrelated to token identity; we have not tested that reading.

\paragraph{Out of domain: a gain H does not explain.}
\looseness=-1 Even for BERT similarity, H holds only in domain: on LAMBADA, $59.3\%$ of the gain survives removing the mean shift, $3.8$ standard errors from the baseline, so there the spread or the ordering of the weights carries part of it.

\paragraph{Limitations.}
\looseness=-1 The scope is one model size ($80$M), one corpus and $50{,}000$ steps; whether the rate effect holds at other model sizes, on other corpora and with longer training is left to future work. All perplexities use the uniform-schedule ELBO, which for the per-token arms is a bound under a forward process they were not trained on. The KeyBERT comparison matches the masking rate but not the spread and has no shuffled control, the two BERT-similarity diagnostic arms have one seed, and our frequency schedule reproduces neither published frequency method. The title-word check verifies the intended ordering but, across our three signals, does not predict the training result. We read the masking rate as the principal in-domain mechanism for BERT similarity, and claim no more.

\begin{ack}
The numerical calculations reported in this paper were partially performed using the EuroHPC Joint Undertaking (EuroHPC JU) supercomputer MareNostrum~5, hosted by the Barcelona Supercomputing Center (BSC). Access to MareNostrum~5 was provided through a national access call coordinated by the Scientific and Technological Research Council of Turkey (T\"UB\.ITAK) National Academic Network and Information Center (ULAKB\.IM). We gratefully acknowledge BSC, T\"UB\.ITAK ULAKB\.IM, and the EuroHPC JU for providing access to these resources and supporting this research.
\end{ack}

\section*{Use of AI Tools}
We used Claude (Anthropic), through the Claude Code assistant, to write and debug the training, evaluation and analysis scripts, to submit and monitor jobs on the compute cluster, to produce the figures, and to edit the text for clarity and consistency. Every experiment was specified and pre-registered by the authors before it was run, and the authors checked all code, numbers and text and take full responsibility for the content. No AI tool was used to generate data, and none is part of the method studied.

\bibliographystyle{plainnat}

\appendix

\section{Training and evaluation configuration}
\label{app:setup}

All arms use a \emph{tiny} DiT (hidden size $512$, $8$ blocks, $8$ attention heads; $80.1$M parameters) with the GPT-2 tokenizer, sequence length $L=256$, $50{,}000$ training steps ($1.64$B token positions), global batch size $128$ (micro-batch $4$, gradient accumulation $32$), AdamW at learning rate $3\times10^{-4}$ ($\beta=(0.9,0.999)$, no weight decay, $2{,}500$ warm-up steps), gradient clipping at norm $1.0$, EMA decay $0.9999$ and bf16 mixed precision, on a single GPU: an NVIDIA RTX 3060 Ti for the upper block of Table~\ref{tab:main} and the BERT-similarity diagnostic arms, and one NVIDIA H100 for KeyBERT and the frequency arms, with identical configuration. The noise schedule is log-linear with $\epsilon=10^{-3}$. All weights are computed once before training (the BERT-similarity and KeyBERT weights with frozen encoders) and cached, so they add no training cost. Arms differ only in the constructor for $w$, except the diagnostic arms below, which also change the loss or the forward process; all other configuration is shared. Each arm has three seeds unless stated otherwise.

\paragraph{Evaluation.}
Perplexities use MDLM's unweighted, uniform-schedule continuous-time ELBO ($T=0$, antithetic time sampling), on the WikiText-103 test and validation splits and on LAMBADA. Checkpoints are selected by validation NLL during training, so the validation column is not fully held out; the test split is scored once, after training. For the constant-weight arm the uniform-schedule ELBO is its own bound up to the reparameterization of Remark~\ref{rem:sched}; for the per-token arms it is a bound under a forward process they were not trained on, and so conservative, and Conjecture~\ref{conj:inv} (Appendix~\ref{app:elbo}) would imply that $w$ does not change the attainable bound.

\paragraph{Diagnostic arms.}
A per-token schedule changes two things at once: how often each token is masked, and how much each masked token's loss counts, through the factor $w_i$. The diagnostic arms in Table~\ref{tab:diag} take these apart. Forward-only keeps the BERT-weighted masking with MDLM's plain $1/t$ loss, and loss-only keeps uniform masking with the $w_i/t$ loss. Because each keeps only one half of the schedule, each is tilted in one direction at every noise level (Appendix~\ref{app:elbo}), so they are diagnostics, not controls. Each has one seed, so we draw no conclusion from them; on the test split neither is below the baseline.

Two frequency variants ask where the frequency arm's cost comes from; both keep its mean weight, spread and masked fraction. Reversing the direction (\emph{rare last}: rare tokens masked last) tests whether the cost depends on which tokens are masked first. It costs less than the frequency arm's $2.27$ ppl but is still worse than the baseline on every seed, by $0.99\pm0.15$ ppl. Dropping the loss factor (\emph{forward-only}) tests whether the cost comes from the loss weighting. It changes the frequency arm by $-0.37\pm0.22$ ppl, inside seed noise, so the cost does not come from the loss factor.

\input{tableA}

\paragraph{The shuffled control.}
The permutation of P2 is deterministic per sequence, hence fixed across seeds, so its runs sample initialization, not permutation. It is also a small intervention: with $\mathrm{sd}(w)=0.170$, shuffling changes a token's masking probability at $t=0.5$ by $12.7\%$ of the mean masking probability on average.

\paragraph{Shares move with seeds.}
The test-split denominator of the shares is only $1.20$ ppl, against a baseline seed span of $0.81$, so shares move with seeds: adding seeds moved P2's share from $52.2\%$ to $30.2\%$ to $48.8\%$, and P1's from $41.2\%$ to $52.1\%$ to $79.1\%$.

\section{Recommended reporting practice}
\label{app:rec}

Applying the same controls to a published schedule, such as DiffusionBERT's, would test whether our findings generalize. For work that introduces a per-token schedule we recommend three practices.
\textbf{(i) Fix the mean or the masked fraction by construction.} Our mean shift followed from two hand-chosen constants, not from a design decision. Any construction that pins a target avoids this: subtracting the measured mean, as P3 does; shifting by a constant to a target masked fraction, as for KeyBERT (Appendix~\ref{app:weights}); setting the intercept so the masked fraction equals the baseline's, as for frequency; or rescaling to the target rate, as \citet{kosmopoulou2025frequency} do. A mean of one fixes $\mathbb{E}[w]$, not the masked fraction, which a spread raises slightly (Section~\ref{sec:hyp}); to compare at a matched masking rate, match the masked fraction.
\textbf{(ii) Check the weights before training}, as in Section~\ref{sec:diag}; the title-word comparison costs minutes on CPU. It verifies the intended ordering, not usefulness: across our three signals its outcome does not predict the training result.
\textbf{(iii) Report a constant-weight control} (P1): by Remark~\ref{rem:sched} it is the schedule change with the signal removed, at the cost of one additional arm.

\section{The loss weight and the per-token ELBO}
\label{app:elbo}

\paragraph{Setting.}
MDLM's log-linear schedule uses $\sigma_t=-\log(1-(1-\epsilon)t)$ with $\epsilon=10^{-3}$, so $\alpha_t=e^{-\sigma_t}=1-(1-\epsilon)t$ and the masking probability of a uniform-schedule token is $1-\alpha_t=(1-\epsilon)t$.

\paragraph{The implementation's weight.}
The training loss multiplies each position's cross-entropy by $\dot\sigma_t/(e^{\sigma_t}-1)$ and then, for a weighted schedule, by $w_i$. With $\dot\sigma_t=(1-\epsilon)/(1-(1-\epsilon)t)$ and $e^{\sigma_t}-1=(1-\epsilon)t/(1-(1-\epsilon)t)$,
\begin{equation}
\frac{\dot\sigma_t}{e^{\sigma_t}-1}\cdot w_i
=\frac{(1-\epsilon)/(1-(1-\epsilon)t)}{(1-\epsilon)t/(1-(1-\epsilon)t)}\cdot w_i
=\frac{w_i}{t},
\label{eq:impl}
\end{equation}
in which $\epsilon$ cancels.

\paragraph{The per-token ELBO weight.}
Under \eqref{eq:p} the masking probability of position $i$ is $1-\alpha_{i,t}=((1-\epsilon)t)^{w_i}$. Differentiating,
\begin{equation}
\frac{|\dot\alpha_{i,t}|}{1-\alpha_{i,t}}
=\frac{w_i(1-\epsilon)^{w_i}t^{w_i-1}}{((1-\epsilon)t)^{w_i}}
=\frac{w_i}{t}.
\label{eq:elbo}
\end{equation}
\noindent Expressions \eqref{eq:impl} and \eqref{eq:elbo} are identical, so the loss reweighting is entailed by the forward-process change: each position's cross-entropy carries the ELBO weight of its own masking process.

\paragraph{When the weight depends on the hidden token.}
Call the \emph{hidden token} the clean token at a masked position. If the weight does not depend on it, as for a constant weight (Remark~\ref{rem:sched}), our loss is the full per-token ELBO. If it does, as for BERT similarity, KeyBERT and frequency, the ELBO for such schedules \citep[Eq.~12]{shi2024md4} has a further term that our loss leaves out, so we do not call the per-token arms' loss their ELBO. We keep MDLM's loss so that the arms differ only in $w$. The extra term belongs to GenMD4's model, whose reverse process unmasks each token at its own rate; our network, like MDLM's, only predicts the hidden token.

\paragraph{No tilt on average over noise levels.}
For such a predictor, what matters is where the loss puts its optimum. Dropping the factor $1-\epsilon$, a token with weight $w$ is masked with probability $t^{w}$, and when masked its loss counts $w/t$. Over all noise levels the two cancel, $\int_0^1 t^{w}\,(w/t)\,dt=1$ for every $w$, so a network that gives the same prediction at every $t$ does best by predicting the true posterior, whatever the weights.

\paragraph{A tilt at each noise level.}
A network can, however, tell $t$ from the number of masked tokens \citep[Prop.~3.2]{zheng2024timeagnostic}. At a single $t$ the two factors no longer cancel, and the optimum becomes $\pi_t(u)\propto p(u)\,w_u\,t^{w_u}$: tilted toward low-weight tokens when few tokens are masked and toward high-weight tokens when many are. The diagnostic arms are tilted in one direction at every $t$: forward-only gives each token a total weight of $1/w$, and loss-only a total weight of $w$.

\paragraph{How large the tilt is.}
We measure it by scoring every hidden validation token under identical masks. BERT-weighted shows the predicted pattern: at the most and least masked blocks its loss exceeds P2's by $0.019\pm0.004$ nats per masked token (paired, mean $\pm$ standard error, $n{=}3$). P2 carries no tilt, since its weights are nearly independent of the hidden token, so the comparison of the two in Section~\ref{sec:disc} may slightly understate the assignment's contribution.

\paragraph{The tilt in the frequency arm.}
Frequency weights are a fixed function of the token type, so the tilt acts on token identity in full. We split validation tokens into five bands of equal training-token share, from the most frequent types to the rarest, and compare the frequency arm with its shuffled control under identical masks. The frequency arm is better on the most frequent band ($-0.07$ nats per masked token) and worse on the rarest ($+0.25$); the bands sum to its perplexity gap, and rare-last shows the mirror image. Splitting further by noise level, in an analysis we did not pre-register, shows the tilt's pattern. When few tokens are masked ($t<0.2$), the frequency arm is worse than its control on every band but the rarest; when many are masked, it is better on the most frequent types ($-0.20$) and worse on the rarest ($+0.25$). It thus favours rare, low-weight types at low $t$ and frequent, high-weight types at high $t$, and rare-last shows the mirror sign pattern. Since most masked tokens occur at high $t$, this is consistent with the net cost falling on rare types; we have not tested it causally.

\begin{conjecture}\label{conj:inv}
The invariance of \citet{sahoo2024simple} holds for the per-token schedule \eqref{eq:p}: no choice of $w$ changes the attainable bound.
\end{conjecture}

\paragraph{Why the single-schedule argument does not establish the conjecture.}
The invariance argument of \citet{sahoo2024simple} rewrites the time integral for a schedule shared by all positions. Applying it position-wise gives, for each $i$, an integral invariant to $w_i$. But the denoiser conditions on the joint mask pattern $x_t$, and under heterogeneous $w$ the number of masked positions at time $t$ is a sum of independent but non-identically-distributed Bernoulli variables with parameters $((1-\epsilon)t)^{w_i}$. For $w$ not constant this is not the law of the count under any uniform schedule at any time, so the per-position rewriting does not compose into a statement about the joint objective. The difference is small in information terms: the mask pattern carries at most $0.0055$ nats per position about the weights, averaged over $t$. Proving or refuting the conjecture would need an argument at the level of the joint law.

\section{Estimator variance}
\label{app:var}

\citet{arriola2025bd3lm} build on the invariance of Section~\ref{sec:bg}: the continuous-time NELBO is invariant to the noise schedule while its Monte Carlo estimator is not, and they report that clipped schedules lower $\mathrm{Var}_{X,t}[\mathcal{L}]$ and, for small block sizes, test perplexity. That is a candidate explanation for the gain that does not involve the signal, so we measured it on the trained checkpoints. No arm was retrained.

\begin{figure}[t]
\centering
\includegraphics[width=\linewidth]{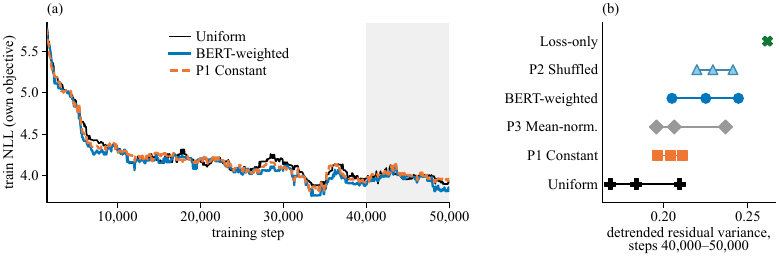}
\caption{(a) Training NLL on WikiText-103 from the run logs, seed 1 of Uniform, BERT-weighted and P1, rolling median over $51$ logged points; levels are not comparable across arms, since each optimizes an objective under its own forward process, and the curves are overlaid only to show the scale of the noise. The shaded window is the one used in (b). (b) Variance of the residuals from a $21$-point rolling median over steps $40{,}000$--$50{,}000$, one point per seed (three per arm, one for loss-only). The residual standard deviation is $0.41$--$0.51$ nats, so a $\pm1$\,sd band would cover most of panel (a)'s late-training range: the step-to-step noise is larger than any gap between the curves. The arms that gain are not the lowest-variance ones.}
\label{fig:trainnll}
\end{figure}

\paragraph{Why one measurement is not enough.}
Our arms do not estimate the same quantity. A weighted arm's objective carries the per-token ELBO weight $w_i/t$, so it is an objective under a different forward process, not a rescaling of the baseline's NELBO. Comparing raw variances across arms therefore compares different objectives. We report two measurements for this reason.

\paragraph{Under each arm's own training process.}
This is the quantity \citet{arriola2025bd3lm} study: the variance of the objective each arm is trained on. It mainly reflects which objective is being estimated, not how well the model learned. We measured it for the five arms of the upper block of Table~\ref{tab:main} and for loss-only, on the same validation draws as below; KeyBERT and the frequency arms were measured only under the common objective. The variances fall into groups set by the forward process. Averaged over seeds (three per arm, one for loss-only), arms whose forward process has $\mathbb{E}[w]=1$ lie at $3.07$--$3.26$ and arms with $\mathbb{E}[w]=1.178$ at $4.76$--$4.97$; loss-only, which has a uniform forward process but a rescaled loss, lies apart from both at $4.40$. Across the six arms, variance correlates with the forward process's $\mathbb{E}[w]$ at $r=0.83$ ($0.99$ without loss-only). Its rank correlation with validation perplexity, $-0.77$, comes from the same grouping: within groups it is $-1$ among the three arms with $\mathbb{E}[w]=1.178$ and $+1$ between the two with $\mathbb{E}[w]=1$, so it has no consistent sign once the forward process is fixed. This measurement therefore cannot separate a variance effect from a change of objective. The training loss logged during the runs (Figure~\ref{fig:trainnll}) has the same problem, since it is also each arm's own objective. Its only comparison between arms with matched objectives, BERT-weighted against P2, which share a weight multiset, shows residual variances $0.41$ standard errors apart.

\begin{figure}[t]
\centering
\includegraphics[width=0.57\linewidth]{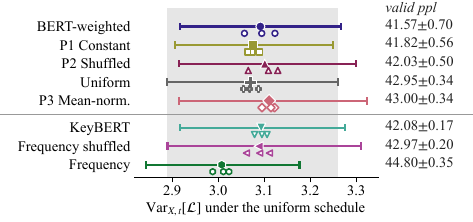}
\caption{NELBO variance under the common uniform schedule, arms as in Table~\ref{tab:main}, ordered by validation perplexity (right; mean $\pm$ sd, three seeds). Filled: seed mean; open: seeds; bars: bootstrap $95\%$ intervals; band: Uniform's. The bars share their draws, so arms are compared through their seeds. Only frequency departs: lowest variance, worst perplexity.}
\label{fig:varppl}
\end{figure}

\paragraph{Under one common objective.}
To compare arms on equal terms, we score every arm with the unweighted uniform-schedule NELBO, the objective the reported perplexities use. Every seed is measured on the same $4{,}695$ draws over $936$ validation sequences. Each seed's interval comes from $2{,}000$ bootstrap replicates that resample whole sequences; because the draws are shared, these intervals mainly reflect which sequences were drawn, which is common to all arms, so we compare arms through their seeds instead. Figure~\ref{fig:varppl} shows the result. Averaged over three seeds, the variances are $3.070$ (Uniform), $3.076$ (P1), $3.088$ (frequency shuffled), $3.092$ (BERT-weighted), $3.093$ (KeyBERT), $3.101$ (P2), $3.111$ (P3) and $3.008$ (frequency). Apart from frequency, the arms differ by no more than seed noise: the standard deviation across their means is $0.014$, against $0.013$ expected from seed noise alone for a three-seed mean (from a pooled within-arm standard deviation of $0.023$). Their validation perplexities, by contrast, span $3.4\%$. Frequency is the exception: each of its seeds lies below every seed of every other arm, including its shuffled control, which shares its weights and masked fraction, yet its validation perplexity is the worst ($44.80$ against the control's $42.97$).

\paragraph{What this does and does not license.}
The arm with the largest gain has variance indistinguishable from the baseline's under the common objective, so we do not attribute the gain to variance reduction. The one clear difference in variance, frequency against its shuffled control, points the other way: lower variance with worse perplexity. We do not read this as contradicting \citet{arriola2025bd3lm}, whose result concerns global schedules at a different scale. What is missing is the direct test. Variance under a common objective is a property of the trained model, while the quantity that governed learning is estimator variance during training, and that was only ever logged under each arm's own objective. Scoring a fixed held-out batch with the uniform-schedule NELBO at intervals during training would settle it at negligible cost. All of this concerns the variance of the loss estimator; the variance of the gradient, which is what the optimizer sees, was not measured.

\section{Weight statistics and the further signals}
\label{app:weights}

\paragraph{Alignment to model tokens.}
BERT similarity is defined on BERT word pieces and KeyBERT relevance on words; both are carried to the model's GPT-2 tokens through characters. Each character takes the weight of the word piece or word covering it, or $\beta=0.5$ if none does: spaces under both signals, punctuation and stop words under KeyBERT, and text beyond BERT's $512$-piece limit per line. A model token's weight is the mean over its characters, so a token with a leading space is pulled slightly toward $0.5$. The end-of-line token appended to each line gets weight $1$ before any arm-level shift, so it trains at $0.822$ under P3 and at $1.543$ under KeyBERT. The mean $v$ in \eqref{eq:w} is taken over every position of the line, including \texttt{[CLS]} and \texttt{[SEP]}; the BERT encoder runs in fp16. Frequency weights are defined on GPT-2 token types, the end-of-line token included, and need no alignment.

\begin{figure}[!h]
\centering
\includegraphics[width=\linewidth]{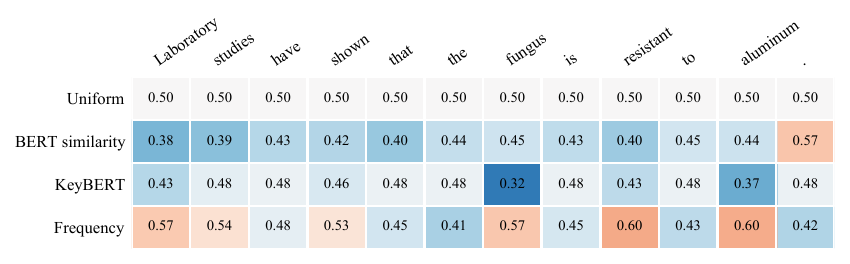}
\caption{Masking probability at $t=0.5$, $((1-\epsilon)t)^{w}$, that each schedule gives to the GPT-2 tokens of one WikiText-103 validation sentence, chosen for its length and whole-word tokens, from the weights each arm trains with. Blue: masked less than under the uniform schedule; red: masked more. BERT similarity masks most tokens less, since its mean weight is $1.178$; KeyBERT protects topical tokens and gives every function word and punctuation mark the same floor; frequency masks rare tokens first.}
\label{fig:example}
\end{figure}

Table~\ref{tab:wstats} gives the statistics of the weights each arm trains with; P2 and the shuffled frequency control share the rows of the arms they permute. Figure~\ref{fig:example} shows the masking probabilities the three signals give to one sentence.

\input{tableE}

\paragraph{BERT similarity and predictability.}
In the check of Section~\ref{sec:diag}, which masks $15\%$ of tokens, BERT's mean surprisal at the masked positions is $1.57$ nats for the highest-weighted fifth of tokens and $3.52$ nats for the lowest, and the rank correlation between weight and surprisal is $-0.181$. The correlation of $-0.017$ with log frequency is computed over token types.

\paragraph{KeyBERT.}
Each word of at least two characters that is not a stop word is embedded on its own with \texttt{all-MiniLM-L6-v2} and scored by the cosine similarity of that embedding to the embedding of its WikiText line (truncated at $256$ word pieces), mapped through the same affine form as \eqref{eq:w}. A word therefore gets one weight per line, whatever its position. Stop words, punctuation and single characters receive the floor $0.5$ before the shift, so no content word ranks below them. The raw mean ($0.635$) masks more than the baseline, so the weights are shifted by a constant ($+0.543$) to BERT-weighted's mean, which also matches its masked fraction ($0.4623$ against $0.4622$). The spread is not matched ($\mathrm{sd}(w)=0.194$ against $0.170$).

\paragraph{Frequency.}
The weight of a token type $x$ is $w(x)=a-b\,I(x)$, with $I(x)$ its unigram surprisal in the training data, so rare tokens get low weights and are masked first. The slope $b$ sets the token-level spread to the BERT-similarity weights' $0.170$, and $a$ sets the masked fraction to the baseline's $0.500$. The shuffled control permutes these weights within each training sequence, as P2 does for the BERT-similarity weights. The title-word check of Section~\ref{sec:diag} compares words, in $64{,}805$ title-word and content-word pairs: BERT similarity and KeyBERT are read at a word's first character, that is, at the word piece's or word's own weight before alignment, and frequency at the token containing that character; under frequency, ties ($0.1\%$ of pairs) are excluded from the $45.8\%$. $14.9\%$ of content words span several tokens; scoring a word by the mean or by the rarest of its tokens gives $45.2\%$ and $40.2\%$, also below chance.

\end{document}

%% file: table1.tex
\begin{table}[t]
\centering\footnotesize\setlength{\tabcolsep}{2.2pt}\renewcommand{\arraystretch}{0.88}
\caption{Perplexity under MDLM's unweighted, uniform-schedule ELBO, identical for every model, on the WikiText-103 test (WT-103) and validation (WT-val) splits and on LAMBADA (LAMB.). $n$ is the seed count; entries are mean $\pm$ std over seeds. \emph{Share} is the fraction of the BERT-weighted improvement an arm reproduces on that dataset, $S_d=100\,(\mathrm{ppl}^{\mathrm{base}}_d-\mathrm{ppl}^{\mathrm{arm}}_d)/(\mathrm{ppl}^{\mathrm{base}}_d-\mathrm{ppl}^{\mathrm{BERT}}_d)$. Baseline seeds span $0.81$ ppl on WT-103; smaller in-domain differences are inside seed noise. The lower block tests two further signals, each at a matched masked fraction: KeyBERT is shifted to BERT-weighted's ($0.462$) with its own spread; frequency is set to the baseline's ($0.500$) and to the BERT-similarity weights' spread, and has a shuffled control. Diagnostic arms are in Appendix~\ref{app:setup}.}
\label{tab:main}
\begin{tabular}{lccccccccc}
\toprule
& & & & \multicolumn{3}{c}{Perplexity $\downarrow$} & \multicolumn{3}{c}{Share (\%)} \\
\cmidrule(lr){5-7}\cmidrule(lr){8-10}
Arm & $n$ & $\mathbb{E}[w]$ & sd$(w)$ & WT-103 & WT-val & LAMB. & WT-103 & WT-val & LAMB. \\
\midrule
Uniform baseline & 3 & 1.000 & 0.000 & 43.46 $\pm$ 0.41 & 42.95 $\pm$ 0.34 & 305.21 $\pm$ 1.96 & --- & --- & --- \\
BERT-weighted & 3 & 1.178 & 0.170 & \textbf{42.26 $\pm$ 0.68} & \textbf{41.57 $\pm$ 0.70} & \textbf{277.45 $\pm$ 7.37} & 100.0 & 100.0 & 100.0 \\
P1 Constant & 3 & 1.178 & 0.000 & 42.51 $\pm$ 0.58 & 41.82 $\pm$ 0.56 & 284.90 $\pm$ 1.97 & 79.1 & 81.5 & 73.2 \\
P2 Shuffled & 3 & 1.178 & 0.170 & 42.87 $\pm$ 0.47 & 42.03 $\pm$ 0.50 & 285.69 $\pm$ 12.14 & 48.8 & 66.8 & 70.3 \\
P3 Mean-norm. & 3 & 1.000 & 0.170 & 43.68 $\pm$ 0.16 & 43.00 $\pm$ 0.34 & 288.76 $\pm$ 5.57 & $-$18.2 & $-$3.9 & 59.3 \\
\midrule
KeyBERT & 3 & 1.178 & 0.194 & 42.73 $\pm$ 0.11 & 42.08 $\pm$ 0.17 & 290.30 $\pm$ 8.98 & 60.6 & 62.8 & 53.7 \\
Frequency & 3 & 1.014 & 0.170 & 45.73 $\pm$ 0.67 & 44.80 $\pm$ 0.35 & 316.89 $\pm$ 28.96 & $-$189.0 & $-$134.5 & $-$42.1 \\
Frequency shuffled & 3 & 1.014 & 0.170 & 43.52 $\pm$ 0.37 & 42.97 $\pm$ 0.20 & 299.31 $\pm$ 13.81 & $-$5.1 & $-$1.5 & 21.3 \\
\bottomrule
\end{tabular}
\end{table}

%% file: tableA.tex
\begin{table}[h]
\centering\footnotesize\setlength{\tabcolsep}{3pt}\renewcommand{\arraystretch}{0.9}
\caption{Diagnostic arms, scored like Table~\ref{tab:main}. Forward-only keeps the BERT-weighted masking with MDLM's plain $1/t$ loss; loss-only keeps uniform masking with the $w_i/t$ loss. The frequency variants keep the frequency arm's weight multiset and masked fraction: \emph{rare last} reverses the direction, \emph{forward-only} drops the loss factor. Single-seed rows carry no reading; compare with the baseline span ($0.81$).}
\label{tab:diag}
\begin{tabular}{lcccccc}
\toprule
Arm & $n$ & $\mathbb{E}[w]$ & sd$(w)$ & WT-103 & WT-val & LAMB. \\
\midrule
Uniform baseline & 3 & 1.000 & 0.000 & 43.46 $\pm$ 0.41 & 42.95 $\pm$ 0.34 & 305.21 $\pm$ 1.96 \\
BERT-weighted & 3 & 1.178 & 0.170 & \textbf{42.26 $\pm$ 0.68} & \textbf{41.57 $\pm$ 0.70} & \textbf{277.45 $\pm$ 7.37} \\
Forward-only & 1 & 1.178 & 0.170 & 43.57 & 42.65 & 288.61 \\
Loss-only & 1 & 1.178 & 0.170 & 44.38 & 43.68 & 286.81 \\
\midrule
Frequency & 3 & 1.014 & 0.170 & 45.73 $\pm$ 0.67 & 44.80 $\pm$ 0.35 & 316.89 $\pm$ 28.96 \\
Frequency, rare last & 3 & 1.014 & 0.170 & 44.45 $\pm$ 0.67 & 43.56 $\pm$ 0.44 & 312.07 $\pm$ 24.74 \\
Frequency, forward-only & 3 & 1.014 & 0.170 & 45.35 $\pm$ 0.83 & 44.47 $\pm$ 0.75 & 299.33 $\pm$ 29.12 \\
Frequency shuffled & 3 & 1.014 & 0.170 & 43.52 $\pm$ 0.37 & 42.97 $\pm$ 0.20 & 299.31 $\pm$ 13.81 \\
\bottomrule
\end{tabular}
\end{table}

%% file: tableE.tex
\begin{table}[h]
\centering\footnotesize\setlength{\tabcolsep}{4pt}\renewcommand{\arraystretch}{0.9}
\caption{Weights as trained, on $20{,}000$ sampled WikiText-103 training blocks; values can differ from the full-data figures quoted in the text in the third decimal (e.g.\ $\mathrm{sd}(w)=0.169$ here, $0.170$ over all tokens). The masked fraction is $\mathbb{E}_w[1/(1+w)]$, the average over $t$ of $t^{w}$; by Jensen's inequality it exceeds $1/(1+\mathbb{E}[w])$ when $w$ varies, so P1 masks slightly less than BERT-weighted. The uniform baseline masks $0.500$.}
\label{tab:wstats}
\begin{tabular}{lccccc}
\toprule
Arm & mean & sd & min & 99th pct. & masked fraction \\
\midrule
BERT-weighted & 1.178 & 0.169 & 0.500 & 1.541 & 0.4622 \\
P1 Constant & 1.178 & 0.000 & 1.178 & 1.178 & 0.4592 \\
P3 Mean-norm. & 1.000 & 0.169 & 0.322 & 1.363 & 0.5040 \\
KeyBERT & 1.178 & 0.194 & 1.043 & 1.806 & 0.4623 \\
Frequency & 1.014 & 0.170 & 0.400 & 1.269 & 0.5000 \\
\bottomrule
\end{tabular}
\end{table}

%% file: main.bbl
\begin{thebibliography}{9}

\bibitem[Achiam et al.(2023)]{achiam2023gpt4}
J.~Achiam, S.~Adler, S.~Agarwal, et~al.
\newblock {GPT-4} technical report.
\newblock \emph{arXiv:2303.08774}, 2023.

\bibitem[Arriola et al.(2025)]{arriola2025bd3lm}
M.~Arriola, A.~Gokaslan, J.~T. Chiu, Z.~Yang, Z.~Qi, J.~Han, S.~S. Sahoo, and V.~Kuleshov.
\newblock Block diffusion: Interpolating between autoregressive and diffusion language models.
\newblock In \emph{ICLR}, 2025.

\bibitem[Austin et al.(2021)]{austin2021structured}
J.~Austin, D.~D. Johnson, J.~Ho, D.~Tarlow, and R.~van~den Berg.
\newblock Structured denoising diffusion models in discrete state-spaces.
\newblock In \emph{NeurIPS}, 2021.

\bibitem[Brown et al.(2020)]{brown2020gpt3}
T.~B. Brown, B.~Mann, N.~Ryder, M.~Subbiah, et~al.
\newblock Language models are few-shot learners.
\newblock In \emph{NeurIPS}, 2020.

\bibitem[Devlin et al.(2019)]{devlin2019bert}
J.~Devlin, M.-W. Chang, K.~Lee, and K.~Toutanova.
\newblock {BERT}: Pre-training of deep bidirectional transformers for language understanding.
\newblock In \emph{NAACL}, 2019.

\bibitem[Grootendorst(2020)]{grootendorst2020keybert}
M.~Grootendorst.
\newblock {KeyBERT}: Minimal keyword extraction with {BERT}.
\newblock Zenodo, 2020. \url{https://doi.org/10.5281/zenodo.4461265}.

\bibitem[He et al.(2023)]{he2023diffusionbert}
Z.~He, T.~Sun, Q.~Tang, K.~Wang, X.~Huang, and X.~Qiu.
\newblock {DiffusionBERT}: Improving generative masked language models with diffusion models.
\newblock In \emph{ACL}, pages 4521--4534, 2023.

\bibitem[Kingma et al.(2021)]{kingma2021vdm}
D.~P. Kingma, T.~Salimans, B.~Poole, and J.~Ho.
\newblock Variational diffusion models.
\newblock In \emph{NeurIPS}, 2021.

\bibitem[Kosmopoulou et al.(2025)]{kosmopoulou2025frequency}
D.~Kosmopoulou, E.~Georgiou, V.~Dorovatas, G.~Paraskevopoulos, and A.~Potamianos.
\newblock Masked diffusion language models with frequency-informed training.
\newblock In \emph{Proceedings of the First BabyLM Workshop}, pages 531--539, 2025.

\bibitem[Lou et al.(2024)]{lou2024discrete}
A.~Lou, C.~Meng, and S.~Ermon.
\newblock Discrete diffusion modeling by estimating the ratios of the data distribution.
\newblock In \emph{ICML}, 2024.

\bibitem[Merity et al.(2017)]{merity2017pointer}
S.~Merity, C.~Xiong, J.~Bradbury, and R.~Socher.
\newblock Pointer sentinel mixture models.
\newblock In \emph{ICLR}, 2017.

\bibitem[Nie et al.(2025)]{nie2025llada}
S.~Nie, F.~Zhu, Z.~You, X.~Zhang, J.~Ou, J.~Hu, J.~Zhou, Y.~Lin, J.-R. Wen, and C.~Li.
\newblock Large language diffusion models.
\newblock \emph{arXiv:2502.09992}, 2025.

\bibitem[Ou et al.(2025)]{ou2025radd}
J.~Ou, S.~Nie, K.~Xue, F.~Zhu, J.~Sun, Z.~Li, and C.~Li.
\newblock Your absorbing discrete diffusion secretly models the conditional distributions of clean data.
\newblock In \emph{ICLR}, 2025.

\bibitem[Paperno et al.(2016)]{paperno2016lambada}
D.~Paperno, G.~Kruszewski, A.~Lazaridou, Q.~N. Pham, R.~Bernardi, S.~Pezzelle, M.~Baroni, G.~Boleda, and R.~Fern\'andez.
\newblock The {LAMBADA} dataset: Word prediction requiring a broad discourse context.
\newblock In \emph{ACL}, 2016.

\bibitem[Sahoo et al.(2024)]{sahoo2024simple}
S.~S. Sahoo, M.~Arriola, Y.~Schiff, A.~Gokaslan, E.~Marroquin, J.~T. Chiu, A.~Rush, and V.~Kuleshov.
\newblock Simple and effective masked diffusion language models.
\newblock In \emph{NeurIPS}, 2024.

\bibitem[Shi et al.(2024)]{shi2024md4}
J.~Shi, K.~Han, Z.~Wang, A.~Doucet, and M.~K. Titsias.
\newblock Simplified and generalized masked diffusion for discrete data.
\newblock In \emph{NeurIPS}, 2024.

\bibitem[Touvron et al.(2023)]{touvron2023llama}
H.~Touvron, T.~Lavril, G.~Izacard, X.~Martinet, et~al.
\newblock {LLaMA}: Open and efficient foundation language models.
\newblock \emph{arXiv:2302.13971}, 2023.

\bibitem[Zheng et al.(2025)]{zheng2024timeagnostic}
K.~Zheng, Y.~Chen, H.~Mao, M.-Y. Liu, J.~Zhu, and Q.~Zhang.
\newblock Masked diffusion models are secretly time-agnostic masked models and exploit inaccurate categorical sampling.
\newblock In \emph{ICLR}, 2025.

\end{thebibliography}
